# Mathematical and AI-Driven Methods for Bead Geometry Prediction in Additive Manufacturing and Cladding

Rakhi Bawa[1], Kaue C. Riffel[2], Pinaki Prasad Guha Neogi[3], Nick Cliffel[3], Rajiv Ramnath[3], Theodore Allen[4], Antonio J. Ramirez[1*]

[1]The Ohio State University, Welding Engineering Program

[2]Formerly The Ohio State University Welding Engineering Program, currently Lincoln Electric

[3]The Ohio State University, Computer Science and Engineering Program

[4]Formerly The Ohio State University, currently University of Massachusetts Amherst Riccio College of Engineering

*Corresponding Author: Antonio J. Ramirez, ramirez.49@osu.edu

## Abstract

Predicting the cross-sectional geometry of overlapping beads is crucial for controlling deposition quality in wire-arc directed energy deposition (DED) and cladding, because uneven bead geometry, particularly at the valley between adjacent beads, promotes lack-of-fusion defects. This work compares three approaches for predicting overlapping bead geometry from single-bead and process data: the tangent overlapping model (TOM), a mathematical model based on a parabolic bead shape; an image-based conditional variational autoencoder (CVAE) that predicts the full normalized bead profile; and an automated deep learning (AutoDL) framework that automates the selection and optimization of the model itself, applied here to tabular data. Single and overlapping beads were deposited with pulsed gas metal arc welding (GMAW) using ER316L wire on A36 steel across a range of wire feed speeds, travel speeds, and stepover distances. TOM predicted bead heights with less than 10% mean absolute percentage error (MAPE) but underpredicted valley height (24.3% MAPE across 44 welded samples). The CVAE scalar valley height MAPE was the highest of the three models (37.2%) yet predicts the entire overlapping bead profile rather than only scalar heights. Through the AutoDL framework of searching for and optimizing a model to regress valley height directly, the valley height MAPE was reduced to 9.42% (10.46% under leave-one-out validation), the lowest of the three approaches. The results show a trade-off between scalar accuracy and full-profile fidelity, which informs model selection by application, development effort, and computational cost. Because AutoDL optimizes the model itself rather than prescribing a single model, it could also be applied to the CVAE in future work.

# 1. Introduction

Wire-arc directed energy deposition (DED) is a metal additive manufacturing (AM) process based on arc welding technologies. Compared with conventional manufacturing routes such as casting, wire-arc DED offers several promising advantages, including reduced lead times, lower material waste, and an improved buy-to-fly ratio [1], [2]. The quality and geometry of the deposited material are highly dependent on numerous process parameters, including welding current, arc voltage, travel speed, and wire feed speed. In addition to these conventional welding parameters, additive manufacturing introduces other critical variables, such as stepover distance, layer height, deposition strategy (toolpath), deposition sequence, interlayer cooling time, torch orientation, and heat distribution throughout the build [3]. These parameters directly influence bead geometry, dimensional accuracy, surface quality, productivity, and the thermal history of the component. However, selecting process parameters has traditionally relied on operator experience and extensive trial-and-error, which is time-consuming and costly, particularly for new materials or component geometries. To overcome these limitations, recent studies have investigated the use of mathematical modeling and artificial intelligence (AI), particularly machine learning (ML) and artificial neural networks (ANN), to optimize process parameter selection and reduce experimental effort [4]–[6].

Machine learning (ML) learns a mapping from inputs to outputs, often from tabular data. In AM, ML has been applied to materials and topology design, manufacturing planning, process optimization, defect monitoring, and quality control [7]. For non-time series tabular data, multi-layer perceptrons are the most used [8]. Complex deep learning architectures such as FT-Transformer and SAINT can underperform simpler ones on small datasets [9], and generating large, high-quality datasets in AM is costly and time-consuming [10], [11]. In wire-arc DED, neural networks have predicted bead geometry with high levels of success across different welding processes [12], which allows control of the deposition geometry. Riffel et al. [13] combined a feedforward neural network with a statistical mapping technique to predict optimal toolpath parameters, particularly the stepover distance between overlapping beads. Xiong et al. [14] compared a neural network with second-order regression for predicting single-bead geometry in GMAW-based rapid manufacturing.

Analytical mathematical models have also been proposed to estimate the optimal stepover between adjacent beads based on their cross-sectional geometry. Suryakumar et al. [15], Ding et al. [16], and Hu et al. [17] developed different geometric formulations, predicting optimal stepover distances of approximately 67%, 73.8%, and 65.57% of the bead width, respectively. Li et al. [18] extended the overlap model to multi-layer, multi-bead parts, and Banaee et al. [19] generalized it to multi-material builds. However, these models rely on assumptions about bead geometry and are typically associated with specific materials and processing conditions, limiting their generalization. This motivates the use of more adaptive, data-driven methods for predicting deposition parameters across broader processing conditions. Mathematical models rely on fixed assumptions about bead geometry, while purely data-driven ML models need datasets that are costly to generate, which motivates combining the two. Reviews of AI in metal AM identify physics-informed AI as a promising and necessary direction: integrating domain knowledge enables accurate predictions outside the training dataset, where data-driven models fail to generalize [10], [20], and reduces the amount of training data required, helping to overcome the small dataset problem in welding and AM [21].

Two categories of physics-informed ML are present in the literature for AM. The first uses physics-based models to generate synthetic data for training an ML model, providing high-fidelity data without the cost of obtaining it experimentally [22]. Mathematical models such as the tangent overlapping model (TOM) are much less computationally intensive for this purpose and still incorporate physically grounded laws [16]; in laser welding, a Gaussian process trained on data from an analytical heat balance equation and corrected with experiments gave higher accuracy with less training data [23]. The second embeds physical laws as constraints in the network layers or loss function, which allows training with fewer samples and faster convergence [24] and has been proven for problems such as alloy solidification, heat transfer, and fluid dynamics [25].

A lighter-weight way of building domain knowledge into a model is through the choice of variables. Mukherjee et al. [26] showed that a small number of dimensionless numbers organize the behavior of fusion-based AM, and Xie et al. [27] demonstrated that such numbers can be learned from scarce measurements. Albrecht et al. [28] and Shen et al. [29] argue that dimensionless groups reduce the factors in a designed experiment and allow low-order models to fit well. The broader case for building physics into models when data are scarce has been made by Karniadakis et al. [30] and, for AM, by Kapusuzoglu and Mahadevan [31]. For bead geometry in wire-arc DED, empirical approaches have typically compared neural networks with second-order regression on the raw process parameters [14]. What has not been examined is which approach best predicts overlapping-bead geometry at untested process settings, when each sectioned specimen costs hours of laboratory time. Answering this requires validation that withholds whole process settings rather than individual runs, following Roberts et al. [32] and using the prediction sum of squares (PRESS) of Allen [33].

While explored in related manufacturing fields, there is a lack of comparison between the use of mathematical modeling, tabular data ML models, or physics-informed ML models for process parameter optimization in wire-arc DED. **This work seeks to compare methods for predicting bead geometry in AM and cladding applications by exploring mathematical and ML-based approaches. Through the implementation and analysis of three different tools, a comprehensive comparison of performance, computational resources, and accuracy is presented, providing insight into the best use cases for both simple and complex state-of-the-art tools in wire-arc DED. The three methods analyzed in this study are the mathematical method TOM, an image-based conditional variational autoencoder (CVAE) model, and an AutoDL (Automated Deep Learning) framework for tabular data. TOM and the CVAE are each a single model whose form is chosen by the researchers, whereas AutoDL automates this selection of the model and optimizes the model parameters.**

# 2. Experimental Setup

The experimental setup used for welding of single and overlapping beads in this study mirrors that described in the author’s prior work [13] and shown in Figure 1. This consisted of an OTC Daihen FD-V8 6-axis welding robot integrated with an OTC Welbee P500L welding power source. The filler metal used in this study was ER316L stainless steel with a diameter of 1.2 mm. The feedstock was deposited onto an A36 low-carbon steel substrate 6.35 mm (1/4 inch) thick. The distance set between the contact tip and substrate was 15 mm. The shielding gas was a mixture of Ar + 2% $CO_2$. A synergic pulsed GMAW process was employed for welding; a schematic of one cycle of the waveform and its parameters are shown in Figure 2. The wire feed speed was varied from 4 to 9 m/min, resulting in the parameters listed in Table 1, measured using an in-situ data acquisition system operating at 5 kHz. The Standup Gain and Falling Gain as shown in Figure 2 were kept constant at 2 and 4, respectively, which control the current rise and fall dynamics of the current ($dI/dt$). All the robot toolpaths were set up in a virtual representation of the real environment (digital twin) set in the offline programming software Autodesk PowerMill 2025 with the additive plug-in.

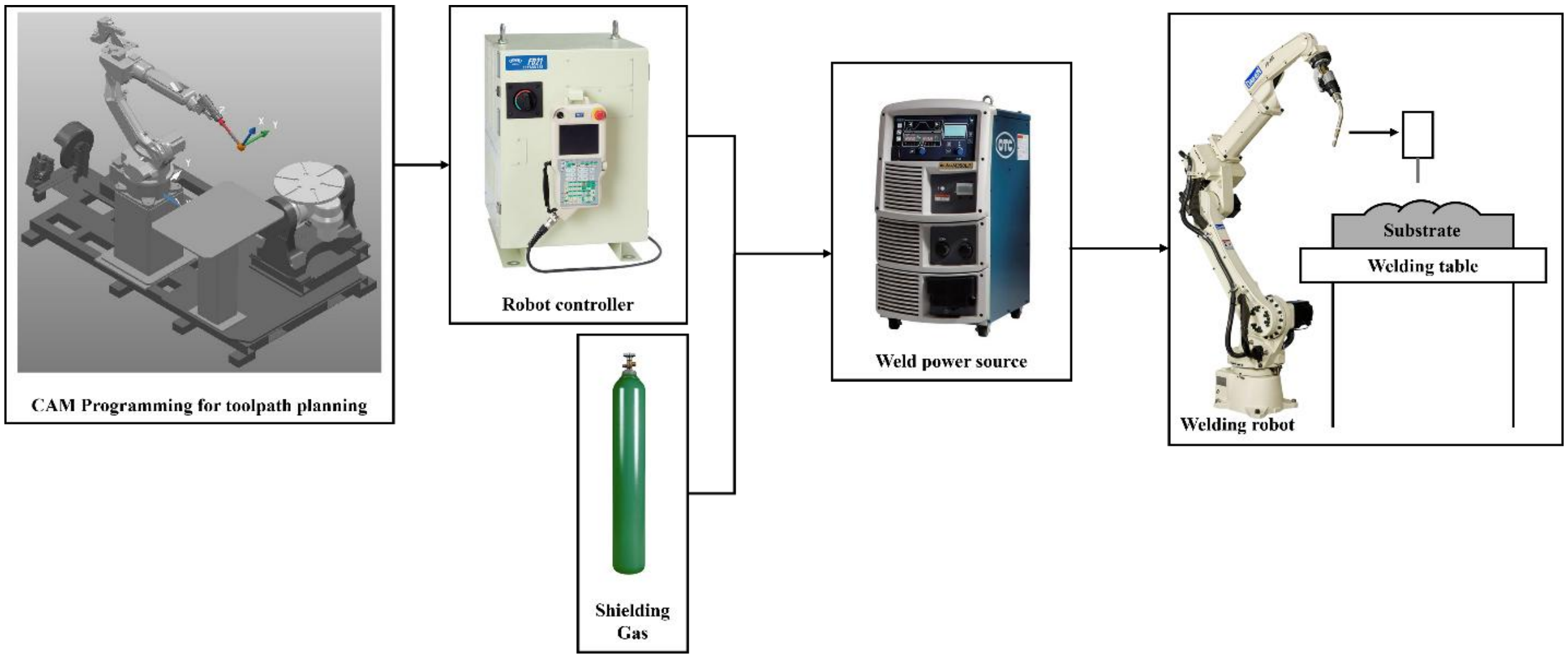

*Figure 1: Wire-arc DED experimental setup composed by a digital twin for offline programming, a welding power source and a 6-axis welding robot.*

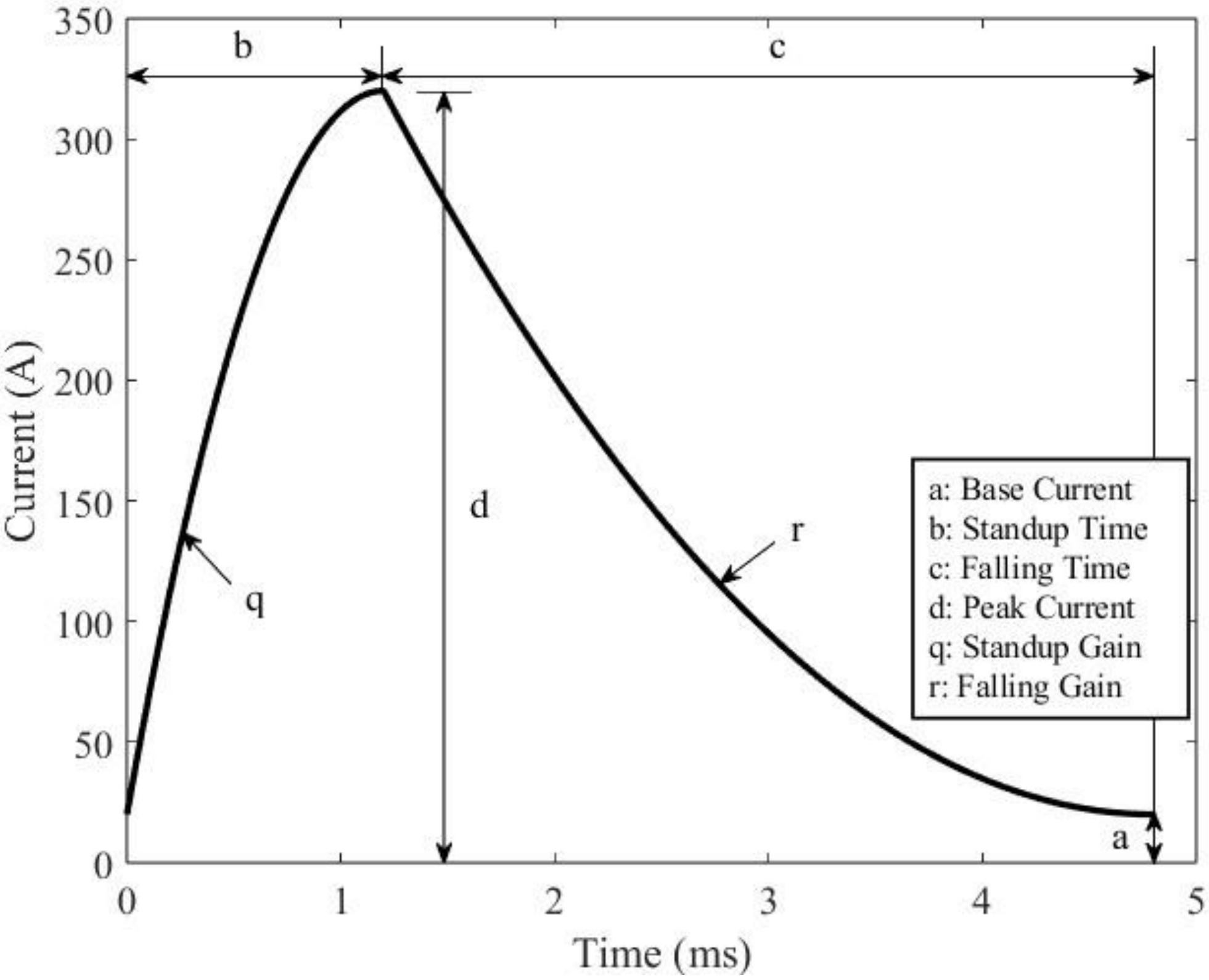

*Figure 2: The schematic of one period of the pulsed waveform applied for the depositions.*

*Table 1: Waveform parameters for each wire feed speed measured from the synergic OTC Pulsed GMAW for ER316L.*

| Wire Feed Speed (m/min) | Base Current (A) | Standup Time (ms) | Falling Time (ms) | Peak Current (A) | Frequency (Hz) |
| --- | --- | --- | --- | --- | --- |
| 4 | 20 | 1.2 | 8.0 | 320 | 109 |
| 5 | 27 | 1.3 | 6.7 | 329 | 125 |
| 6 | 33 | 1.5 | 5.3 | 338 | 146 |
| 7 | 43 | 1.5 | 4.2 | 346 | 175 |
| 8 | 54 | 1.6 | 3.3 | 355 | 203 |
| 9 | 69 | 1.6 | 2.5 | 363 | 243 |

Single and overlapping beads were welded with the above-described set-up. Single beads were done to determine the experimental limits of the process and the stepover distance based on the bead width (i.e., the minimum and maximum welding speed, wire feed speed, and stepover distance for a continuous, quality deposition). Additionally, single beads were used as input to the TOM. The single bead parameters are shown in Table 2. The process window in this work was defined focusing on the wire feed speed and travel speed to represent the upper and lower limits of typical welding applications of pulsed GMAW based on the literature [34]. Further explanation behind the process parameter window selected for this work is explained in the author’s prior literature [13].

*Table 2: Travel speed and wire feed speed combination matrix for the single bead.*

| Travel Speed (cm/min) | Wire Feed Speed (m/min) |
| --- | --- |
| 20 | 4 |
| 25 | 4 |
| 24 | 5 |
| 28 | 5 |
| 26 | 6 |
| 32 | 6 |
| 20 | 7 |
| 45 | 7 |
| 28 | 8 |
| 45 | 8 |
| 28 | 9 |
| 45 | 9 |

The design of experiments (DOE) used in this study tested the parameters of wire feed speed, travel speed, and stepover distance. Forty-four (44) overlapping beads were also welded, with the parameters shown in the first four columns of Table 3. For each travel speed (TS) and wire feed speed (WFS) pair (e.g., 20-4 corresponding to a travel speed of 20 cm/min and wire feed speed of 4 m/min), overlapping beads were welded at stepovers ranging from 60% to 90% of the bead width. Experimentation from prior work showed that the stepover percent which gave the flattest deposition was between 70% and 80%, so each TS-WFS pair was welded at stepover percentages of 70%, 75%, and 80%.

After welding the single and overlapping beads, each sample was cross-sectioned at two locations along the deposition length, both within the steady-state area, separated by 20 mm. These cross-sections were then ground up to 1200 grit until the surface was planar and the weld bead contour was visible. Samples were etched with 2% Nital to reveal the stainless steel filler metal from the carbon steel base plate. Pictures of the cross-sectional area of each sample were taken using a Keyence digital microscope model VHX-7000N. For the overlapping beads, lines were drawn to determine bead height and valley height following the schematic in Figure 3.

A paired t-test was run for each metric between the measurements for the two cross-sections of each sample, with no test returning a p-value less than 0.05, as presented in Table 4. This concluded that there was no statistically significant difference between the measurements taken from the first cross-section versus the second-cross section. The average of each metric between the two cuts was then used for future data analysis, as is reported in Table 3.

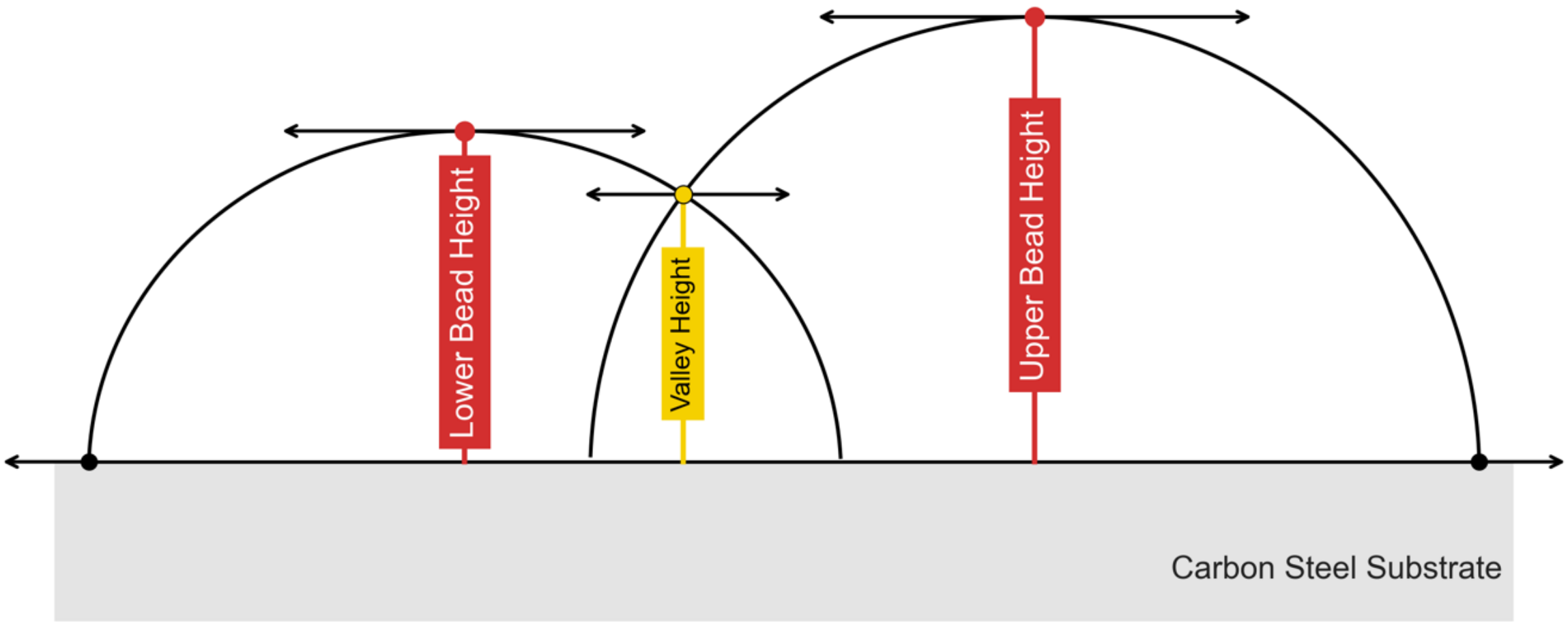

*Figure 3: Schematic of measurements for each weld cross-section:*

*Table 3: Weld parameters and average of measurements from two cross-sections of overlapping bead welds*

| Travel Speed (cm/min) | Wire Feed Speed (m/min) | Stepover Distance (mm) | Nominal Stepover Percentage | Upper Height (mm) | Lower Height (mm) | Valley Height (mm) | Ratio of Bead Heights |
|---|---|---|---|---|---|---|---|
| 20 | 4 | 4 | 0.6 | 4.96 | 3.75 | 3.83 | 1.32 |
| 20 | 4 | 4.32 | 0.7 | 4.58 | 2.98 | 3.30 | 1.54 |
| 20 | 4 | 4.98 | 0.75 | 4.14 | 3.34 | 3.33 | 1.24 |
| 20 | 4 | 5.38 | 0.8 | 4.13 | 3.43 | 3.34 | 1.20 |
| 20 | 4 | 5.9 | 0.9 | 4.36 | 3.77 | 1.86 | 1.16 |
| 28 | 5 | 5.0 | 0.7 | 4.14 | 3.26 | 3.19 | 1.27 |
| 28 | 5 | 5.1 | 0.75 | 3.51 | 2.87 | 2.79 | 1.23 |
| 28 | 5 | 5.8 | 0.8 | 3.78 | 3.36 | 2.98 | 1.13 |
| 45 | 7 | 4.7 | 0.6 | 2.85 | 2.59 | 2.22 | 1.10 |
| 45 | 7 | 5.2 | 0.7 | 3.12 | 2.40 | 2.42 | 1.30 |
| 45 | 7 | 5.41 | 0.75 | 3.34 | 2.69 | 2.59 | 1.24 |
| 45 | 7 | 6.06 | 0.8 | 2.89 | 2.68 | 2.28 | 1.08 |
| 45 | 7 | 7 | 0.9 | 2.73 | 2.66 | 0.84 | 1.03 |
| 26 | 6 | 5.8 | 0.7 | 4.27 | 3.45 | 3.36 | 1.24 |
| 26 | 6 | 6.4 | 0.75 | 4.14 | 3.35 | 3.31 | 1.24 |
| 26 | 6 | 6.6 | 0.8 | 3.72 | 3.25 | 2.90 | 1.15 |
| 20 | 7 | 6.8 | 0.6 | 4.85 | 4.02 | 3.87 | 1.21 |
| 20 | 7 | 6.98 | 0.7 | 5.33 | 4.47 | 4.05 | 1.19 |
| 20 | 7 | 8.04 | 0.75 | 4.95 | 4.65 | 3.89 | 1.06 |
| 20 | 7 | 8.32 | 0.8 | 4.47 | 4.24 | 3.56 | 1.06 |
| 20 | 7 | 10.2 | 0.9 | 4.36 | 4.18 | 1.02 | 1.04 |
| 25 | 4 | 3.4 | 0.6 | 4.73 | 3.41 | 3.81 | 1.40 |
| 25 | 4 | 4.4 | 0.7 | 3.84 | 2.83 | 3.00 | 1.35 |
| 25 | 4 | 4.6 | 0.75 | 3.81 | 3.04 | 2.98 | 1.25 |
| 25 | 4 | 5.2 | 0.8 | 3.40 | 2.95 | 2.63 | 1.15 |
| 25 | 4 | 5.0 | 0.9 | 3.98 | 3.68 | 3.38 | 1.08 |
| 24 | 5 | 4.9 | 0.7 | 4.62 | 3.86 | 3.82 | 1.20 |
| 24 | 5 | 5.7 | 0.75 | 4.00 | 3.33 | 3.27 | 1.21 |
| 24 | 5 | 5.6 | 0.8 | 4.33 | 3.94 | 3.54 | 1.10 |
| 32 | 6 | 5.1 | 0.7 | 4.23 | 3.67 | 3.53 | 1.15 |
| 32 | 6 | 6.1 | 0.75 | 3.44 | 2.99 | 2.80 | 1.15 |
| 32 | 6 | 5.8 | 0.8 | 4.27 | 3.32 | 2.97 | 1.29 |
| 28 | 8 | 7.0 | 0.7 | 4.36 | 4.02 | 3.71 | 1.09 |
| 28 | 8 | 7.3 | 0.75 | 4.23 | 3.80 | 3.59 | 1.11 |
| 28 | 8 | 8.0 | 0.8 | 3.98 | 3.76 | 3.07 | 1.06 |
| 28 | 9 | 7.4 | 0.7 | 4.50 | 4.19 | 3.75 | 1.07 |
| 28 | 9 | 7.7 | 0.75 | 4.26 | 3.89 | 3.17 | 1.10 |
| 28 | 9 | 8.5 | 0.8 | 4.23 | 4.11 | 3.37 | 1.03 |
| 45 | 8 | 5.6 | 0.7 | 3.33 | 3.08 | 2.73 | 1.08 |
| 45 | 8 | 5.8 | 0.75 | 3.53 | 3.06 | 2.84 | 1.15 |
| 45 | 8 | 6.4 | 0.8 | 3.33 | 3.10 | 2.59 | 1.07 |
| 45 | 9 | 6.2 | 0.7 | 3.53 | 3.25 | 2.95 | 1.09 |
| 45 | 9 | 6.6 | 0.75 | 3.53 | 3.23 | 2.81 | 1.09 |
| 45 | 9 | 7.0 | 0.8 | 3.19 | 3.11 | 2.48 | 1.02 |

*Table 4: T-Test results from measurements taken in two cross-sections of weld beads showing no significant difference between measurements from each cut.*

| | Ratio of bead heights | Valley Height | Upper Bead Height | Lower Bead Height |
|---|---|---|---|---|
| Paired, two-tailed T-Test p-value | 0.506 | 0.614 | 0.513 | 0.945 |

# 3. Model Methods

## 3.1 Tangent Overlapping Model Methods

The Tangent Overlapping Model (TOM) is the mathematical model proposed by Ding et. al. [16] which represents each weld bead as a parabolic function, and the profile of two overlapping beads as a piecewise function depending on the stepover distance [16]. This model was implemented for the welds described above, and the TOM prediction of the overlapping bead profile is compared to the experimentally observed profile. Implementation of the TOM model begins with fitting a parabolic function to the experimentally observed single bead profile with a certain TS-WFS pair (from the single bead cross-sectional image). The parabolic function is then used in the mathematical derivation of the overlapping bead profile piecewise function. Extraction of the single bead profile was done using ImageJ software; Fitting of the parabolic function and derivation of the overlapping bead profile piecewise function were done using MATLAB code, which can be found in the online repository for this work. This output piecewise function is overlaid onto the cross-sectional image of the experimental overlapping beads with the same scale to analyze the TOM accuracy. In addition, the bead heights and valley height as predicted by the TOM piecewise function are compared to experimentally measured values, with the mean absolute percentage error (MAPE) reported.

When fitting a parabolic function to the single bead profile for the TOM, the model function assumes the form shown in Equation 1. A different parabolic function is fit to each single bead, i.e., each TS-WFS pair.

$$\text{Single bead model: } y = ax^2 + c\text{; bead height: } c\text{; bead width: } 2\sqrt{-\frac{c}{a}}. \tag{1}$$

Following this fit, the overlapping bead profile is derived based on the stepover distance. The stepover distance is either greater than or less than the ideal case of 73.8% of the bead width reported by Ding et al. [16]. For both cases, the model describes the derivation of the overlapping bead profile; however, it does not include the detailed calculations/derivation steps that must be conducted [16]. These steps are explained in this work, with the explicit mathematical derivation and MATLAB code available in the online repository for this work. If the stepover distance is greater than 73.8% (such as in the case of the overlapping beads welded with 75%, 80%, and 90% stepover distances in this experiment), Ding et. al. [16] assume that each bead in a multi-bead weld will have the same height, leaving only the tangent line of the valley connecting the two beads to be derived. The piecewise function for the overlapping bead profile in this case is shown in Equation 2, where $a$ and $c$ come from the parabolic single bead model, $d$ is the stepover distance calculated as shown in Equation 3, $k$ is the slope of the tangent line between the two beads, and $x_b$, $x_c$, and $y_c$ are the coordinates from the intersection points with the first bead or second bead, respectively. [16].

$$\mathrm{y} = \begin{cases} ax^2 + c, & x < x_b \\ k(x - x_c) + y_c, & x_b < x < x_c \\ a(x - d)^2 + c, & x > x_c \end{cases} \tag{2}$$

$$d = stepover\ percentage * bead\ width \tag{3}$$

When the stepover distance is less than 73.8% however (such as in the case of the overlapping beads welded with 60% and 70% in this experiment), the derivation of the overlapping bead profile is more complex, as the second bead height becomes larger than the first bead height due to the large overlapping area. With this additional unknown of the second bead height, the derivation must balance the condition of tangency, where the valley intersects with the second bead profile smoothly, and area balance, ensuring material volume is conserved according to the paper's integral equations for the valley area and the overlapping area. The piecewise function for the overlapping bead profile in this second case is shown in Equation 4, where $c$ is the bead height of the first bead, $c_2$ is the bead height of the second bead, $d$ is the stepover distance calculated as shown in Equation 3, and $m$ is the slope of the tangent line between the two beads, and $x_b$, $x_c$, and $y_c$ are the coordinates from the intersection points with the first bead or second bead, respectively. [16].

$$y = \begin{cases} ax^2 + c, & x < x_b \\ m(x - x_c) + a(x_c - d)^2 + c_2, & x_b < x < x_c \\ a(x - d)^2 + c_2, & x > x_c \end{cases} \tag{4}$$

Extracted from these piecewise functions of the overlapping bead profiles are the bead heights ($c$ and $c_2$) and the valley height, which is then compared to these same measured values from the experimentally welded overlapping beads (average of two cross-sections). The mean absolute percentage error (MAPE) is calculated to evaluate the TOM fit with the formula in Equation 5, where $A_i$ is the experimental value and $P_i$ is the TOM prediction.

$$MAPE = \frac{1}{n}\sum_{i=1}^{n} \frac{|A_i - P_i|}{A_i} \tag{5}$$

## 3.2 CVAE ML Model Methods

The values in Table 3 collected for each set of overlapping beads are useful descriptors of the bead geometry, but they do not fully describe the final weld geometry. As presented in the literature, bead geometry is an important parameter for mitigating defects in multi-bead cladding deposition, such as lack of fusion, and can also be used as a metric for evaluating dilution, microstructure, and performance [36], [37]. Two deposited profiles can have similar peak and valley heights while differing strongly in flank slope, valley curvature, bead asymmetry, width distribution, and deposited area. As additional layers are printed, small differences in the overlapping bead geometry may compound, causing defects and limiting the geometric input available to properly parameterize subsequent passes. Therefore, the second approach of this study uses image-based AI techniques to predict the full normalized weld shape $y(x)$ after two beads are welded side by side. The height metrics are treated as interpretable summaries of a predicted curve rather than as the main target. This makes the method closer to a shape-prediction problem than to a regression problem over a small set of manually chosen dimensions. Weld bead contours were converted into normalized profile curves, then used to train and evaluate a conditional variational autoencoder (CVAE) with process parameters, single-bead geometry, and TOM baseline bead description encodings as inputs.

The raw data for the image-based CVAE model comes from the same source as for the mathematical model and tabular data ML tool (the single and overlapping bead cross-sectional images). For each image, the bead boundary was traced. The line serves as the ground-truth contour from which the bead profile is extracted. The extraction procedure segments the annotation, smooths the detected boundary, estimates the substrate baseline from the profile edges, and converts the boundary into a height curve. Each curve is width-normalized to $x \in [0, 1]$, height-normalized, and resampled to 200 points. This creates a consistent numerical representation of both the single-bead input and the overlapped-bead target. For each overlap sample, the CVAE conditioning vector includes process parameters used to weld the bead(s) in the input image, the corresponding single-bead profile descriptors, scalar shape features, TOM-derived descriptors, and eight rule-based weld-geometry descriptors. The process parameters used directly in the model’s vector are TS, WFS, and stepover. The textual descriptions encode domain statements such as whether the stepover corresponds to a stable TOM case or a stronger-overlap case, whether the valley should be a smooth molten transition, and whether the second bead is expected to become taller under small stepover. In this work, these inputs are called rule-based weld-geometry descriptors because the implementation uses rule-based metallurgical descriptors and soft consistency constraints, not a general-purpose simulator.

The image-based model uses a CVAE because the desired output is not a single scalar height, but rather a complete weld cross-section. A deterministic regressor can learn an average curve, but a conditional latent-variable model is a better match for a small experimental dataset in which the same nominal process settings can still produce slightly different profile shapes due to annotation variation, local bead morphology, and unmodeled process noise. Let $c$ denote the conditioning vector containing process, single-bead, TOM-descriptor, shape, and metallurgical-description features; let $z$ denote the latent variable; and let $y$ denote the Fourier-coded target profile. During training, the encoder in Equation 6 receives the measured target profile and conditioning vector and outputs a latent mean and variance. A latent sample is drawn using the reparameterization step shown in Equation 7 and the decoder in Equation 8 reconstructs the Fourier coefficients of the overlapped-bead profile. At inference time, the decoder is conditioned only on the input features; multiple latent samples are decoded and averaged to obtain the predicted full profile. The predicted Fourier coefficients are transformed back into a 200-point profile. The reconstructed profile is then lightly smoothed using a third-order Savitzky–Golay filter with an 11-point window to suppress small point-to-point oscillations while preserving the overall bead geometry.

$$q_{\phi}(z \mid y, c) \tag{6}$$

$$z = \mu + \sigma\epsilon \tag{7}$$

$$p_{\theta}(y \mid z, c) \tag{8}$$

The CVAE objective combines reconstruction error, KL regularization, and soft physics-guided geometric consistency penalties shown in Equation 9. The use of conditional latent-variable modeling with reconstruction and KL-divergence objectives follows the established CVAE framework for structured and stochastic output prediction [38], [39]. The Fourier reconstruction term is the primary learning objective. The KL term regularizes the latent space so that the model can represent plausible variations in the predicted profile. In addition to the standard CVAE terms, physics-guided consistency penalties are incorporated into the training objective, following the broader principle of integrating known physical constraints into variational generative models [40]. In the present model, the area term encourages consistency of the deposited cross-sectional area, the smoothness term discourages nonphysical oscillations in the valley/intersection region, and the asymmetry term encourages the expected right-bead height increase for low stepover. These are deliberately soft penalties: the traced profile measurements remain the primary target, while the additional terms guide the CVAE toward physically plausible full-shape predictions.

$$\mathcal{L} = \mathcal{L}_{Fourier} + \lambda_{KL}\mathcal{L}_{KL} + \lambda_{area}\mathcal{L}_{area} + \lambda_{smooth}\mathcal{L}_{smooth} + \lambda_{asym}\mathcal{L}_{asym} \tag{9}$$

- $\mathcal{L}_{Fourier}$ is the **Fourier reconstruction loss**, which measures the difference between the predicted and ground-truth Fourier coefficients representing the full weld-bead profile. This is the primary prediction loss.
- $\mathcal{L}_{KL}$ is the **Kullback–Leibler (KL) divergence loss**, which regularizes the CVAE latent space so that the learned latent distribution remains close to a standard normal distribution and supports generation of plausible weld profiles.
- $\mathcal{L}_{Area}$ is the **cross-sectional area consistency loss**, which penalizes differences between the area under the predicted weld profile and the target cross-sectional area.
- $\mathcal{L}_{Smooth}$ is the **valley smoothness loss**, which penalizes excessive curvature or high-frequency oscillations in the central valley/intersection region between the two beads, encouraging a smooth transition.
- $\mathcal{L}_{Asym}$ is the **bead-height asymmetry loss**, which penalizes predictions having the wrong left-to-right bead-height relationship when stronger overlap is expected to make the second bead taller.
- $\lambda_{KL}$**,** $\lambda_{Area}$**,** $\lambda_{Smooth}$**,** $\lambda_{Asym}$ are **weighting coefficients** that control the relative contribution of each auxiliary loss term to the total CVAE training objective.

For the CVAE model, it is important to clarify that TOM is not the proposed predictive model. It is used in two limited roles: first, as a physically motivated baseline for comparison, and second, as a source of auxiliary descriptors that help condition the CVAE. A parabolic approximation is fitted to the single-bead profile, and TOM estimates a side-by-side profile using stepover-dependent overlap cases. For larger stepover values, the two beads retain similar heights and the valley is smoothed by a tangent construction. For smaller stepover values, TOM allows the second bead to become taller through a volume-balance and tangency calculation. The dataset contains 12 TOM Case 2 samples and 12 TOM Case 3 samples. In the results, TOM is therefore interpreted as a comparator, not as the central contribution.

The CVAE model is evaluated on the 24 overlap profiles using leave-one-out cross-validation (LOOCV). In each fold, one complete overlapped-bead profile is held out as the test sample, while the model is trained on the remaining samples; this process is repeated until every profile has served once as the held-out sample. LOOCV is a well-established cross-validation procedure for estimating out-of-sample predictive performance and is particularly useful when the available dataset is limited because each fitted model retains nearly all available observations for training [41], [42]. This procedure ensures that every reported CVAE prediction is generated for a profile that was not included in that fold's training set.

Within each fold, the training inputs are standardized, the target profiles are represented in Fourier space, and the training set is augmented using profile flips, small noise perturbations, and interpolations between compatible samples. The CVAE is trained for 500 epochs per fold in the v7 implementation. At test time, the held-out sample is represented only by its process parameters, single-bead profile features, TOM-derived descriptors, and rule-based weld-geometry descriptors; the CVAE then predicts the complete overlapped-bead profile. The CVAE is the primary predictive model reported here. Ridge regression, kernel ridge regression, Gaussian process regression, a deterministic conditional generator, weighted ensembles, the simple geometric overlap model, and TOM are included as comparison models and baselines.

## 3.3 AutoDL ML Model Methods

The first two models, TOM and the CVAE, were selected and designed by the researchers. The third approach in this study automates the selection of the model and model parameter optimization, including its data preprocessing, architecture, and hyperparameters, for a given dataset and prediction target. To develop high-performing deep learning pipelines for valley height predictions, an Automated Deep Learning (AutoDL) framework was utilized (made available in the online repository for this work). AutoDL consists of automating the traditionally human-centric process of developing deep learning pipelines. In general, AutoDL is the process of searching for high-performance deep learning pipelines consisting of data preprocessing methods, a neural network architecture, and neural network hyperparameters. This search process is typically automated by optimizing the performance of the deep learning pipeline on an evaluation dataset as a proxy for how the pipeline will perform on unseen data. The performance of the network is optimized through an optimization process, with typical optimization processes within AutoDL being evolutionary search, reinforcement learning, and Bayesian optimization. Because this framework is not tied to a specific model family, it could be applied to optimize other models, such as the CVAE model described in Section 3.2. This is left for future work.

As stated above, to develop tabular machine deep learning pipelines we employed an AutoDL framework named AutoOpt. This process consists of three main stages: (1) dataset formatting, (2) running the AutoOpt optimization process, and (3) evaluation of the developed deep learning pipeline. Stage 1 consisted of taking the dataset and formatting into the format accepted by the AutoOpt framework. When working with tabular datasets, AutoOpt accepts a python dictionary of pytorch tensors. The dictionary must have a key value pair with the key “labels”. This key value pair represents the labels to be used for supervised learning. All other key value pairs are considered to be inputs to the network.

Stage 2 of this process is running the AutoOpt optimization process. This consists of three major steps: dataset creation, creation of the optimization process, and running of said optimization process. The first step is creating the dataset. The dataset object provides access to the underlying data, preprocessing logic, and establishes how candidate networks are evaluated during the optimization process. The second step is creating the optimization process. During this step, the code sets the parameters that control the optimization process. Here the major decisions made are the metric to optimize for, the type of model considered, and the generation strategy employed. Here employed is a bag of neural networks, optimizing for mean absolute percentage error, and selecting the best performing network when generating new candidates. Following this, the code creates the optimizer object and provides access to the dataset and set options. The third step then is running the optimization process.

Stage 3 of the process evaluates the generated deep learning pipeline. The generated deep learning pipelines are evaluated using two separate evaluation schemes which are explained in Section 3.4.3.

The deep learning pipelines constructed consist of multi-branch style networks and/or bags of multi-branch style neural networks. Multi-branch style neural networks are a more advanced version of multi-layer perceptrons, as described in the literature in detail [35]. As stated above, automated deep learning (AutoDL) essentially consists of applying optimization processes to the development of deep learning pipelines. The optimization process applied here is a two-stage process where each stage is based on a variation of the hill climbing process. The first stage consists of optimizing a set number of parameters and the second stage consists of adding parameters to later be optimized through the first stage. In general, the pipelines produced through this method, whether part of a bag or not, consist of a normalization method, followed by a feature extraction method, and a neural network. When going from input data to output, the data is first normalized, feature extraction is then performed and the output from the feature extraction process is then fed into the neural network to produce the final output.

Utilizing this process provides the major benefit of being able to rerun the process without the need for human intervention. This means that as additional samples are collected, the process can automatically be rerun and produce more accurate models for use. This also means that if more expressive input features are found the process can automatically be rerun and produce more accurate models for use. This process also provides the major benefit of being domain agnostic, meaning that it can be utilized on similar problems without the need for human intervention.

## 3.4 Model Validation

### 3.4.1 Tangent Overlapping Model Validation

The TOM is a mathematical representation of the overlapping bead geometry, so evaluation of this model is done by calculating mean absolute percentage error in the metrics of upper bead height, lower bead height, and valley height.

### 3.4.2 CVAE ML Model Validation

The image-based CVAE was validated using leave-one-out cross-validation (LOOCV) on the 24 overlapping-bead profiles included in the full-profile dataset. In each validation fold, one complete experimentally measured overlap profile was withheld as the test sample, and the CVAE was trained using the remaining 23 profiles. This procedure was repeated until each of the 24 profiles had served once as the held-out test sample. LOOCV is a well-established approach for estimating out-of-sample predictive performance and is particularly applicable to limited experimental datasets because nearly all available observations remain available for model training in each fold [41], [42].

To prevent information from the held-out target profile from entering the training procedure, data augmentation and standardization were performed independently within each fold after removal of the test sample. Thus, profile flipping, noise perturbation, and interpolation were applied only to the training profiles, and the feature and target scalers were fitted only to the resulting training data. The held-out profile was not used during model fitting or augmentation. At inference, the CVAE received only the conditioning information available for the held-out case, including the process parameters, corresponding single-bead descriptors, TOM-derived descriptors, and rule-based weld-geometry descriptors. Because the CVAE is stochastic, 20 latent samples were decoded for each held-out case and averaged to obtain the final predicted profile.

The primary metric is pointwise RMSE between the normalized predicted curve and the normalized ground-truth curve, as shown in Equation 10. This metric scores the entire weld shape, including peaks, flanks, and the valley/intersection region. Consequently, errors in the bead peaks, outer flanks, valley/intersection region, and overall profile shape all contribute to the reported metric. The final CVAE validation score is calculated as the mean of the 24 individual held-out-profile RMSE values.

$$\text{RMSE} = \sqrt{\frac{1}{N}\sum_{i=1}^{N}(y_i - \hat{y}_i)^2}, \quad N = 200 \tag{10}$$

### 3.4.3 AutoDL ML Model Validation

To evaluate the tabular deep learning pipelines generated through the application of AutoOpt an AutoDL platform, two evaluation schemes were applied. The first evaluation scheme applied was generating ten (10) “train, evaluation, test” splits over the dataset, where the train dataset consists of 60% of the available data samples, the evaluation dataset consists of 20% of the available data samples, and the test dataset consists of 20% of the available data samples. A deep learning pipeline is generated using the evaluation dataset as a proxy for performance on the test dataset. The generated pipeline was then trained over the train and evaluation dataset for each split and used to predict the test dataset, ensuring that the test data was not utilized in the training process. For each split, the mean absolute percentage error for the test dataset was then calculated on the valley height prediction. To produce a final numerical result, the average of the calculated mean absolute percentage error was taken.

The second evaluation scheme applied was leave one out cross evaluation. These evaluation metrics were applied one after another. Therefore, the deep learning pipeline is the same as the deep learning pipeline used in the previously discussed evaluation scheme. Leave one out cross evaluation consists of training the generated deep learning pipeline on all but a single data sample, the trained pipeline is then used to predict the single sample. The final resulting numerical value is calculated by repeating this process for every sample in the dataset. Once a prediction is generated for every sample, the mean absolute percentage error is calculated over the entire dataset on the valley height prediction.

# 4. Results

## 4.1 Tangent Overlapping Model Results

Comparing the predicted overlapping bead profile from the TOM to the observed overlapping bead profile from the experimental welds is done by comparing the upper bead height, lower bead height, and valley height values. This is summarized in Figure 4, which shows the accuracy of the TOM prediction for each of the 44 welded samples, as well as the MAPE of the TOM predictions compared to the experimentally measured values, revealing the limitation of the TOM in accurately predicting the valley height of the overlapping beads. Figure 4 illustrates not only the inaccuracy of the TOM valley height prediction but specifically the tendency of the TOM to underpredict the valley height. This is expected given the purely mathematical representation of the overlapping beads does not account for any molten material flow or wetting behavior of the material, as shown in the overlaid TOM prediction on the experimental cross-section of an overlapping bead weld in Figure 5. While the bead height predictions have high accuracy with less than 10% MAPE, the TOM valley height prediction is 24.3%, proving that the representation of the valley between the beads as a sharp point fails to align with physical reality.

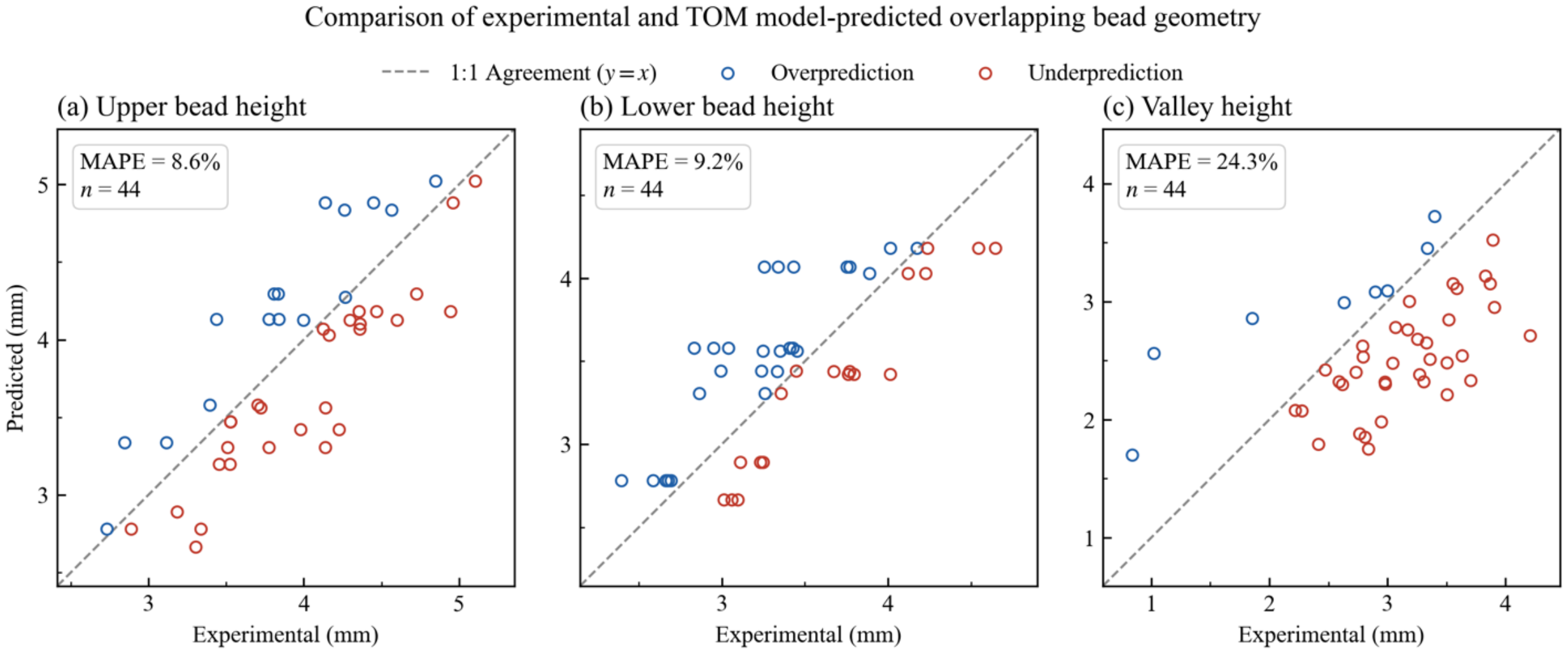

*Figure 4: Summary of TOM predictions of bead metrics for overlapping bead welds*

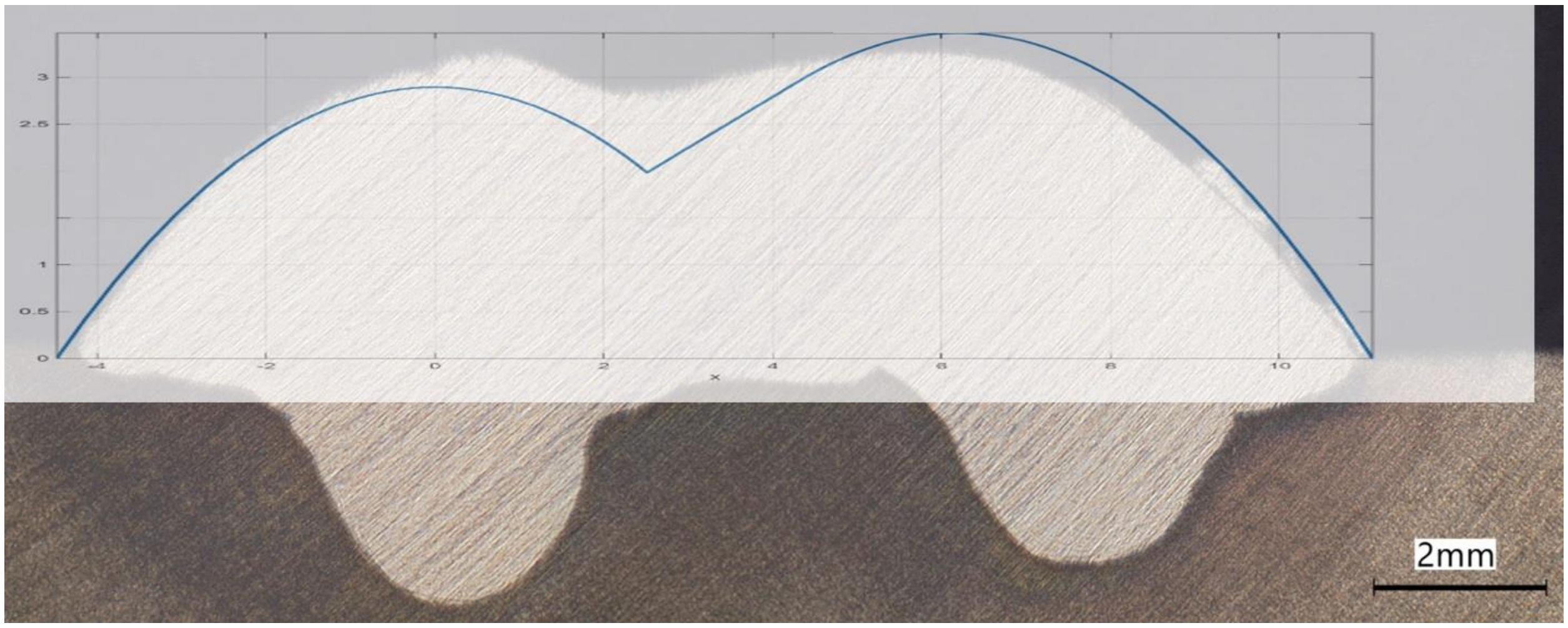

*Figure 5: TOM prediction overlaid on experimental overlapping bead with TS of 45 cm/min, WFS of 9 m/min, and stepover distance of 70% showing limitations of TOM in accounting for material flow at valley*

## 4.2 CVAE ML Model Results

The CVAE with rule-based weld-geometry descriptors encoding is the best-performing single model, achieving an average leave-one-out RMSE of 0.0697. This represents a 50.0% reduction in full-profile RMSE relative to the TOM baseline and a 63.5% reduction relative to the simple geometric overlap baseline (duplication of single bead profile with known stepover distance separating the two single bead profile centers). The weighted ensemble models are included for completeness, but neither outperforms the CVAE. These results support treating the CVAE as the primary predictive model rather than TOM or a post-hoc ensemble. The full profile predictions from the CVAE model are shown in Figure 7.

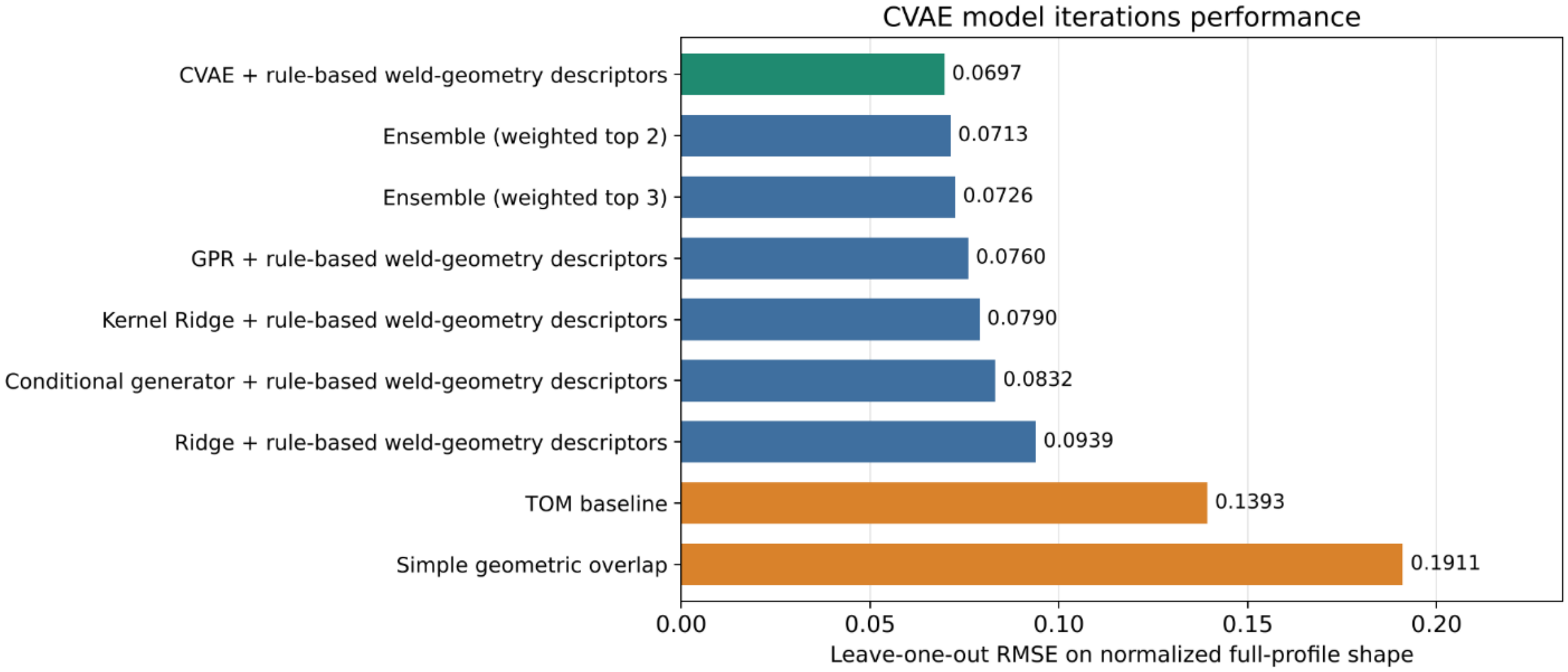

*Figure 6: Model comparison using leave-one-out RMSE on the full normalized profile. The labels use rule-based weld geometry descriptors terminology.*

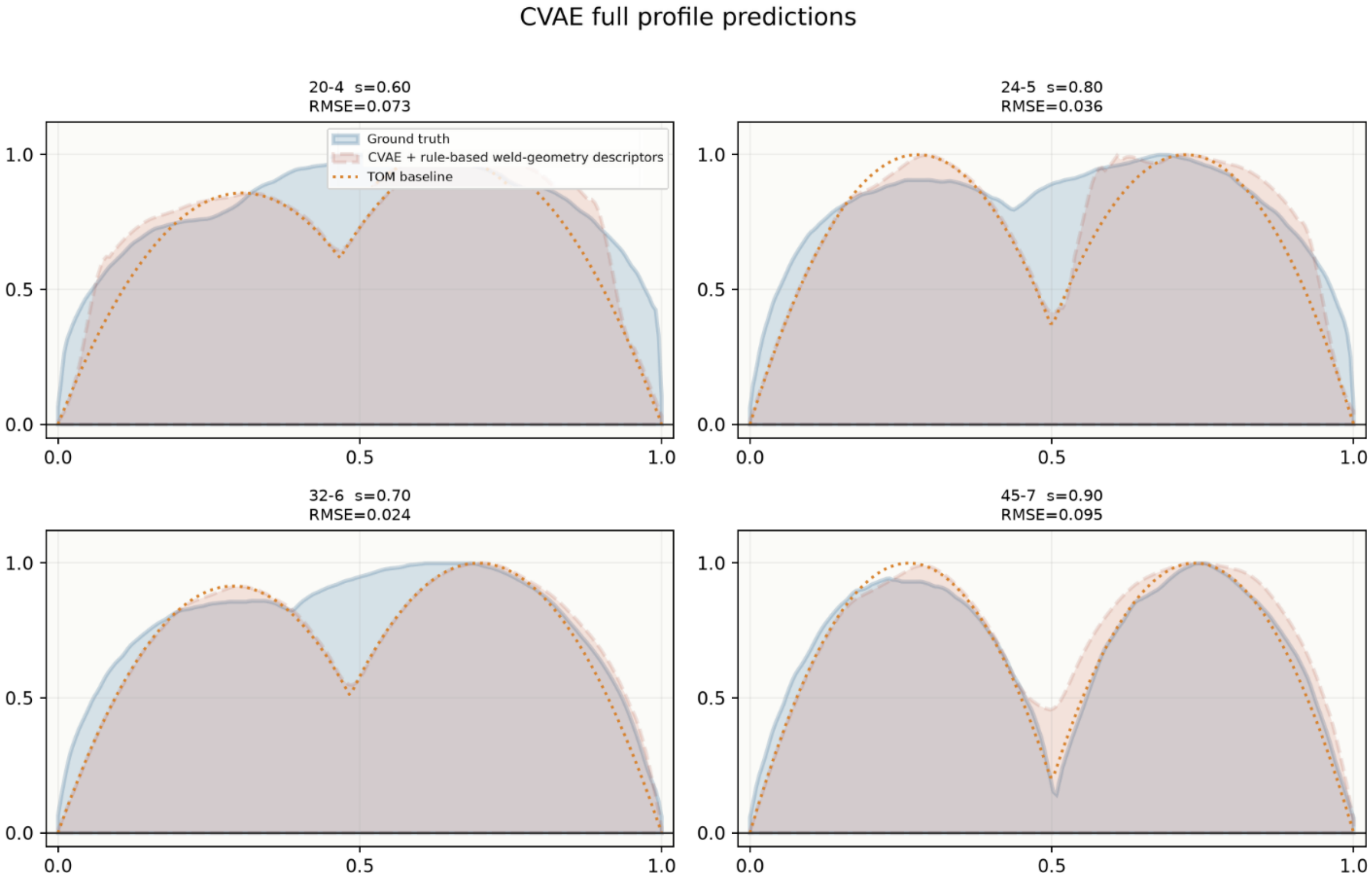

*Figure 7: CVAE representative full-shape predictions. The CVAE model is evaluated on the complete cross-sectional profile rather than only peak and valley heights.*

The main objective of the CVAE is to predict the complete weld cross-sectional profile. Consequently, characteristics such as local bead heights, valley behavior, flank geometry, and overall profile area can all be evaluated after the full profile has been generated. In contrast, approaches that predict only a small number of geometric metrics cannot directly capture deviations across the remainder of the profile.

TOM is therefore included in Table A 1 primarily as a baseline comparator, whereas the full-profile RMSE reported in Figure 6 provides the principal quantitative measure of model performance.

## 4.3 AutoDL ML Model Results

Running the optimization method described in Section 3.3 resulted in a deep learning pipeline made up of a normalization method, a feature extraction method, and a multi-layer perceptron (MLP) with a single hidden layer. A standard scaler normalizer was applied as the normalization method. Principal Component Analysis (PCA) was applied as the feature extraction method. The MLP structure consisted of a hidden layer with 1,290 neurons and a softsign activation function. The network was trained with a NAdam optimizer for 145 epochs with a batch size of 60. During training, mean absolute error was employed as the loss function. The network was trained using a step learning rate scheduler with a step size of 36 and learning rate gamma of 0.2. The resulting model only having a single layer makes sense, due to the limited number of datapoints available for training. This seems to have prevented larger models from outperforming the single hidden layer model.

The network described above resulted in an average mean absolute percentage error of 0.0942 (9.42%) for the valley height prediction. This average mean absolute percentage error was generated by the scheme described above in Section 3.4.3. This average was created using ten (10) separate “train, evaluation, test” splits with 8 models being trained and averaged for each split. This network resulted in a leave one out cross validation mean absolute percentage error of 0.1046 (10.46%). This mean absolute percentage error was generated by the leave one out cross validation error described above in Section 3.4.3. Each prediction was generated by averaging the predictions made by 8 individual models trained over all other samples. The true values and predicted values are displayed in Appendix B.

To provide more information to the tabular machine learning model in an attempt to improve performance, the dataset was augmented with the predictions generated by the Tangent Overlap Model (TOM), followed by rerunning the optimization process described in Section 3.3. This process resulted in a model consisting of a normalization method, followed by a feature extraction process, and a neural network. The normalization process selected was a min-max scalar and the feature extraction method selected was PCA producing an output dimensionality of 9. The resulting neural network consisted of a single hidden layer and an output layer. The hidden layer consisted of a linear layer with 780 neurons, an identity activation function (no activation function), followed by a layer normalization. As dictated by the problem structure the output layer consists of a single node and an identity activation function.

This second generated network produced an average bagged error of 0.1125 (11.25%) and produced a leave one out mean absolute percentage error of 0.1143 (11.43%). The produced predictions that generated the 0.1143 mean absolute percentage error are shown in Appendix B.

The results of both tabular ML model iterations are summarized in Table 5. While produced average bagged error and leave one out error for the second generated network are higher than the error rates produced by the network generated without the TOM predictions, the second network generated with data including the TOM predictions produced closer values between the average bagged error and leave one out error of 0.1125 and 0.1143. This suggests a reduction in variance through the inclusion of the TOM model. However, this could be a result of the difference in the splits produced for the two separate optimization processes, and further work would be required to verify a reduction in variance between the two predictions. Nevertheless, both iterations of the AutoDL model produced MAPE in valley height prediction around 10%, which was far lower than the TOM MAPE of 24.3%.

*Table 5: AutoDL ML model results in valley height prediction*

| AutoDL Model Iteration | MAPE | MAPE from Validation |
| --- | --- | --- |
| Without TOM predictions | 9.42% | 10.46% |
| With TOM predictions | 11.25% | 11.43% |

# 5. Discussion

The three modeling approaches progress from a purely analytical, physics-dericed model (TOM), to a full-shape generative model with an architecture designed by the user (CVAE), to a framework that automates the selection and optimization of the model itself (AutoDL), which in this work produced a scalar data-driven regressor. By comparing these three models, it highlights distinct trade-offs in accuracy, development effort, and computational cost, revealing insights regarding the optimal model for implementation depending on application.

## 5.1 Accuracy

All three models are designed for prediction of each bead height and the valley height. TOM predicts bead heights accurately (<10% MAPE) but its valley height predictions are a clear weak point, reaching a MAPE of 24.3% across the 44 welded samples — consistent with its purely geometric derivation, which cannot capture molten material flow at the bead intersection.

A large part of the TOM valley height error originates from its assumed bead shape rather than unmodeled flow or wetting alone. TOM represents each single bead as a parabola, which fills two thirds of its bounding rectangle. The fullness of the measured beads can be checked directly by comparing the cross-sectional area of each single bead, which follows from the wire feed speed, travel speed, and wire diameter ($A = a_{\mathrm{w}} \cdot \mathrm{WFS}/\mathrm{TS}$, where $a_{\mathrm{w}}$ is the wire cross-sectional area), with the rectangle formed by its measured width $w$ and height $h$. This fill factor, $F = A/(w \cdot h)$, averages 0.80 across the twelve TS-WFS pairs (standard deviation 0.05), so the beads in this study are considerably fuller than the parabolas assumed by TOM and carry more metal into the valley between adjacent beads. As a result, the valley in the experimental welds remains filled to larger stepovers than TOM anticipates. Fitting the point at which the valley begins to collapse to the sectioned overlapping beads alone gives approximately 79% of the bead width, whereas the flat-top rule of Suryakumar et al. [15] (67%) and the tangent rule of Ding et al. [16] (73.8%) both place the collapse too early. This is consistent with the systematic underprediction of valley height by TOM shown in Figure 4. Molten material flow and wetting at the bead intersection may still contribute, but they are not required to explain most of the discrepancy.

Differences in bead fullness between parameter sets also explain individual cases that would otherwise appear to be outliers. At a nominal stepover of 90% of the bead width, the 25-4 parameter set ($F = 0.86$) still shows a filled valley (normalized valley height of 0.946 in Table A 1, against 0.207 predicted by TOM), whereas the 20-7 parameter set ($F = 0.74$) has collapsed to roughly a quarter of the bead height. Because TOM assumes the same parabolic fullness for every parameter set, it cannot distinguish between these two cases. Profile-based models such as TOM should therefore be checked against the measured fullness of the single bead before being applied to a new material or parameter set.

The CVAE model outputs the entire profile of the overlapping beads with a leave-one-out RMSE of 0.0697 on the full normalized profile. Because the CVAE predicts the entire profile rather than a small set of scalar heights, it additionally captures flank slope, valley curvature, and bead asymmetry that the other two approaches cannot represent at all. However, to compare the performance of the CVAE model to the other two models analyzed in this work, the accuracy of the valley height prediction must be analyzed. Because the input to the CVAE model is a normalized profile, the outputs are also normalized. Therefore, the MAPE of the valley height prediction by the CVAE was only calculated after mapping the normalized outputs of the model back to the same length scale used by the other two models, and then compared against ground truth measurements. As shown in Table 6, the CVAE model actually performs the worst in the prediction of the scalar valley height. A tradeoff is then established between an entire profile prediction, which may match better to experimental welds across the entire weld bead, but is not highly accurate in predicting scalar geometrical features of the welds such as valley height.

The AutoDL model, by directly regressing valley height rather than deriving it from bead geometry, cuts this error substantially: 9.42% average MAPE (10.46% under leave-one-out validation). This is roughly a 15-percentage-point improvement over TOM on the same quantity and the lowest valley height MAPE of the three approaches, as shown in Table 6. Because the AutoDL searched over multiple candidate models and selected the best-performing one for this data and goal, the result reflects an optimized model.

*Table 6: MAPE of the three models in valley height prediction*

| | TOM | CVAE | AutoDL |
| --- | ---: | ---: | ---: |
| Valley Height MAPE | 24.3% | 37.2% | 9.42% |

## 5.2 Development Effort

TOM required the least data to build — a single calibration bead per parameter set, fitted via ImageJ and MATLAB — but its fixed parabolic functional form imposes a hard ceiling on achievable accuracy. Further improvement would require deriving a new physical model rather than retraining. The CVAE required the most manual upfront effort of the three — manually tracing bead contours from cross-sectional images and designing the conditional encoding scheme (process parameters, single-bead geometry, and TOM descriptors). However, this additional effort is required to produce full overlapping bead profile predictions rather than scalar values. In contrast, the development effort for the AutoDL model is only setting up the dataset as the AutoOpt platform is already built. This is an advantage, as the pipeline can be re-optimized automatically as new data is collected without further manual model design.

## 5.3 Computational Cost

TOM has the lowest computational cost being a closed-form piecewise function. On the other hand, both ML approaches concentrate their computational cost in development and training. The CVAE’s training cost comes from optimizing a generative model over image-derived profile targets. AutoDL's cost is dominated by its two-stage hill-climbing architecture search across candidate bagged MLPs. Once trained, all three models are cheap to evaluate, so the meaningful cost differential across the three approaches is in development and training, not deployment.

TOM remains useful as a fast, minimal-data-required first estimate of bead heights when valley geometry is not critical to the application (given single bead profiles have been previously welded and characterized geometrically for a range of wire feed speeds and travel speeds), however, in the applications of welding, the valley geometry is often critical as this is where interlayer defects often occur such as lack of fusion defects from uneven bead geometry in the previous layer. The CVAE is the strongest choice when full cross-sectional geometry matters — for instance, predicting flank slope or asymmetry to anticipate defect risk in subsequent printed layers — and its higher development cost is justified by the richest output of the three methods and its lower full-profile error relative to the TOM and simple geometric overlap baselines, even though its scalar valley height accuracy is lower. The CVAE model’s output of the full overlapping bead profile could then be fed into a modeling software to analyze geometrical accuracy of a printed component with a complex geometry. Thermomechanical effects such as residual stresses and distortion could also be incorporated in this model using FEA, forming a comprehensive and powerful tool for wire-arc additive manufacturing and cladding applications. Superior in accuracy is the AutoDL model, which is preferable when a compact, automatically retrainable scalar predictor is needed and some labeled data exists. When building the capability for printing or welding of a material, as new data is obtained this model can be automatically retrained and improved upon, making it a valuable inter-lab tool for research and development. Because AutoDL optimizes the model rather than using a pre-selected architecture, the two ML approaches are complementary. In fact, the AutoDL framework could be applied to the CVAE model itself, and likely would improve the accuracy of its valley height prediction.

## 5.4 Process Parameter Optimization Capability

The TOM, CVAE, and AutoDL-generated neural network each allow a user to predict the bead characteristics or the full overlapping bead profile for a given set of process parameters. However, the number of possible parameter combinations for a given weld is large, which makes it infeasible for a user to evaluate the model output for every combination. Selecting parameters that improve a quantity associated with the weld, such as reducing the valley area or the depth of the valley between adjacent beads, therefore requires an optimization process. Unlike the model optimization performed by the AutoDL framework (which optimizes model parameters), this optimization process keeps the trained model fixed and optimizes the input weld parameters. To demonstrate this capability, two optimization strategies were implemented using the AutoDL-generated neural network. The goal of this optimization capability was to create a useable tool, where the user inputs the wire feed speed, travel speed, and single bead width of interest and the tool calculates the optimal stepover distance so that the overlapping bead profile is as close to flat as possible. For the applications of additive manufacturing and cladding, each layer should be flat to avoid defects between layers due to uneven bead geometry.

The first strategy is a gradient-based optimization. Because the AutoDL-generated network is differentiable, a forward and backward pass through the network gives the gradient of the predicted output with respect to its inputs. The objective function, which is modeled by the network, is then minimized with respect to the stepover distance using a bounded optimization solver such as L-BFGS-B or TNC, so that the solution stays within the valid process window. Although this strategy was used here to optimize a single variable, it extends directly to optimizing several variables at once, such as stepover distance, travel speed, and wire feed speed.

The second strategy is a brute-force search. A fixed number of candidate values (3000 in this work) is spread evenly over the valid range of the variable being optimized. The model generates a prediction of the target metric for each candidate, and the candidate that gives the minimum value is selected as the optimal point. In this work, candidate values of travel speed are spread out over the range encompassing the bounds of the 44 welded samples, and the travel speed which generates the smallest target metric, such as valley area, is selected as the optimal point. This approach is simple and reliable for a single variable, but the number of model evaluations grows exponentially with the number of variables, so it becomes computationally infeasible as more variables are optimized together.

The two strategies differ in which models they can be used with. The brute-force search only requires that the model can be evaluated for each candidate, so it can be used with all three models developed in this work (TOM, CVAE, and the AutoDL-generated neural network). The gradient-based method requires gradients of the model output with respect to its inputs. In the present implementation, these are only available for the AutoDL-generated neural network. While these optimization strategies are not fully carried out with results reported here, future work to create these optimization strategies is suggested.

# 6. Conclusions

This study compared three approaches for predicting the cross-sectional geometry of overlapping wire-arc DED beads deposited with pulsed GMAW (ER316L on A36 steel): a physics-derived tangent overlapping model (TOM), an image-based conditional variational autoencoder (CVAE), and an automated deep learning (AutoDL) framework that selects and optimizes a model for tabular data. The main conclusions are as follows.

1. TOM predicts the bead heights well (MAPE below 10%) but is least reliable at the valley, with a valley height MAPE of 24.3% across the 44 welded samples and a systematic underprediction. A large part of this error comes from the parabolic bead shape assumed by TOM. The measured single beads were fuller than a parabola (average fill factor of 0.80 versus 0.67), so the valley stays filled up to larger stepovers than TOM anticipates. The valley began to collapse near 79% of the bead width, later than the 67% and 73.8% predicted by the flat-top and tangent rules.

2. The CVAE predicts the full, normalized cross-sectional profile and reached an average leave-one-out RMSE of 0.0697, which is 50.0% lower than TOM’s full profile prediction. Unlike the other two approaches, it also represents flank slope, valley curvature, and bead asymmetry. However, when its normalized output was mapped back to physical units, its scalar valley height MAPE (37.2%) was higher than that of TOM and AutoDL. Accurate full-profile prediction and accurate scalar valley height prediction are therefore separate objectives, and the present CVAE does not achieve both.

3. Regressing the valley height directly with the AutoDL framework reduced the valley height MAPE to 9.42% (10.46% under leave-one-out validation), roughly 15 percentage points below TOM on the same quantity.

4. The models differ in developmental effort and cost. TOM needs only a calibration bead per parameter set and is the cheapest to run, but its fixed functional form limits the accuracy that can be reached. The CVAE required the most manual effort, since the bead contours had to be traced from cross-sectional images and the conditioning scheme designed. AutoDL requires mainly the preparation of the dataset in the correct format and a short script to run the optimization, and it can be retrained automatically as new data are collected. Once trained, all three models are inexpensive to evaluate.

5. The choice of model depends on the application. TOM is useful as a fast first estimate of bead heights when single-bead data are available and the valley is not critical. The CVAE is preferable when the full cross-sectional shape is needed, for example as input to geometric accuracy or defect-risk analyses of subsequent layers. Finally, AutoDL is preferable when an accurate scalar valley height is needed and some labeled data exists.

The conclusions are limited by the small datasets (44 welded overlapping bead samples) and by a single filler metal, substrate, and welding process. Future work should extend the datasets to other materials and processes and examine how the strengths of the scalar and full-profile models can be combined, for example by using the accurate AutoDL valley height prediction to constrain the CVAE profile. In addition, because the AutoDL framework optimizes the model and model parameters itself, a future step for this work is to apply this framework to the CVAE to improve full-profile prediction and its scalar valley height accuracy.

# 8. Funding

This work was supported in part by The Ohio State University Materials Research Seed Grant Program, funded by the Center for Emergent Materials, an NSF-MRSEC, grant DMR-2011876, the Center for Exploration of Novel Complex Materials, and the Institute for Materials and Manufacturing Research.

# 9. Author information

CRediT roles

Conceptualization: Rakhi Bawa, Kaue C. Riffel, Pinaki Prasad Guha Neogi, Nick Cliffel, Rajiv Ramnath, Theodore Allen, Antonio J. Ramirez

Data Curation: Rakhi Bawa, Kaue C. Riffel, Pinaki Prasad Guha Neogi, Nick Cliffel

Formal Analysis: Rakhi Bawa, Pinaki Prasad Guha Neogi, Nick Cliffel
Funding Acquisition: Rajiv Ramnath, Theodore Allen, Antonio J. Ramirez
Methodology: Rakhi Bawa, Kaue C. Riffel, Pinaki Prasad Guha Neogi, Nick Cliffel
Supervision: Kaue C. Riffel, Rajiv Ramnath, Theodore Allen, Antonio J. Ramirez
Writing – original draft: Rakhi Bawa, Kaue C. Riffel, Pinaki Prasad Guha Neogi, Nick Cliffel
Writing – review & editing: Rakhi Bawa, Kaue C. Riffel, Rajiv Ramnath, Theodore Allen, Antonio J. Ramirez

# 10. Ethics declarations

The authors declare that they have no competing interests.

# 11. Data Availability

Supplemental dataset and code are hosted in a repository through code.osu.edu: https://code.osu.edu/weld-bead-geometry-predictions/2026_paper_modeling/-/tree/f9819da35053f90dfbcf354b1b664a04ea60a964/.

# 12. Appendices

## Appendix A: CVAE ML Model Results

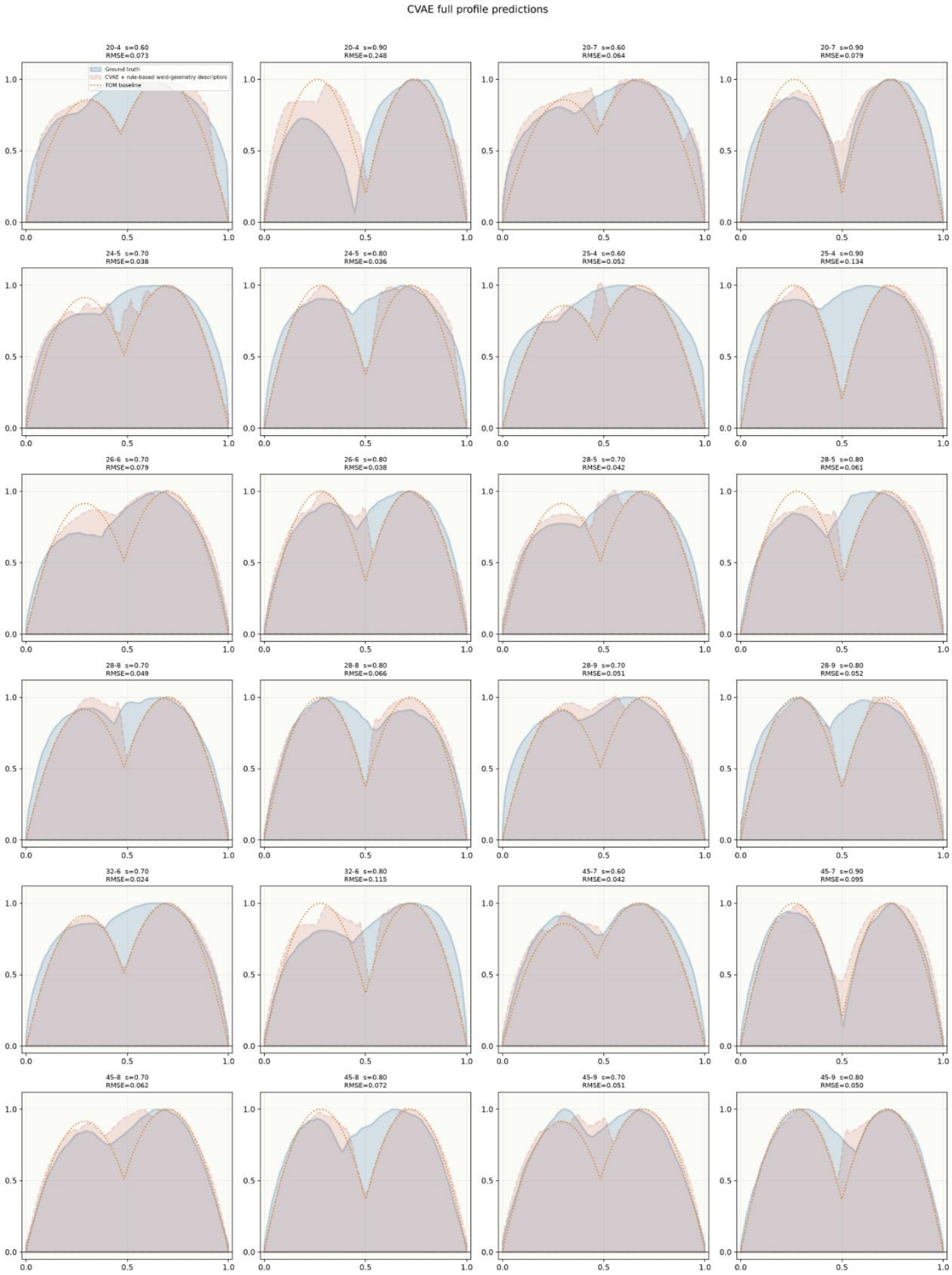

*Figure A 1: Leave-one-out predictions for all overlap samples. The blue region represents the ground-truth profile derived from the hand-drawn red boundary, the red dashed curve represents the CVAE prediction reconstructed from the saved v7 plots, and the orange dotted curve represents the TOM baseline. CVAE height summaries were extracted for all 24 samples.*

Table A 1 reports the left-bead, valley/intersection, and right-bead heights extracted from the corresponding profile curves. These quantities are useful for interpretation and for comparison with earlier height-based prediction workflows, but they should be viewed as summary descriptors of the predicted profile rather than as the primary prediction target. For calculation of the CVAE’s valley height MAPE, the normalized outputs were mapped back to physical length scale prior to comparison with the ground truth valley heights.

| Sample | Stepover | Ground Truth Left | Ground Truth Valley | Ground Truth Right | CVAE Left | CVAE Valley | CVAE Right | TOM Left | TOM Valley | TOM Right |
|---|---|---|---|---|---|---|---|---|---|---|
| 20-4 | 0.60 | 0.997 | 0.997 | 1.000 | 0.858 | 0.647 | 1.003 | 0.858 | 0.618 | 1.000 |
| 20-4 | 0.90 | 0.729 | 0.073 | 1.000 | 0.972 | 0.289 | 1.003 | 1.000 | 0.207 | 1.000 |
| 20-7 | 0.60 | 0.906 | 0.906 | 1.000 | 0.938 | 0.675 | 1.003 | 0.858 | 0.618 | 1.000 |
| 20-7 | 0.90 | 0.875 | 0.268 | 1.000 | 0.922 | 0.552 | 1.004 | 1.000 | 0.207 | 1.000 |
| 24-5 | 0.70 | 0.959 | 0.959 | 1.000 | 0.875 | 0.659 | 1.001 | 0.915 | 0.514 | 1.000 |
| 24-5 | 0.80 | 0.906 | 0.796 | 1.000 | 0.998 | 0.415 | 1.000 | 1.000 | 0.374 | 1.000 |
| 25-4 | 0.60 | 0.980 | 0.980 | 1.000 | 1.022 | 0.822 | 1.000 | 0.858 | 0.618 | 1.000 |
| 25-4 | 0.90 | 0.946 | 0.946 | 1.000 | 0.992 | 0.253 | 1.002 | 1.000 | 0.207 | 1.000 |
| 26-6 | 0.70 | 0.887 | 0.887 | 1.000 | 0.899 | 0.899 | 1.004 | 0.915 | 0.514 | 1.000 |
| 26-6 | 0.80 | 0.920 | 0.734 | 1.000 | 1.001 | 0.563 | 1.002 | 1.000 | 0.374 | 1.000 |
| 28-5 | 0.70 | 0.912 | 0.912 | 1.000 | 0.938 | 0.938 | 1.007 | 0.915 | 0.514 | 1.000 |
| 28-5 | 0.80 | 0.850 | 0.850 | 1.000 | 0.897 | 0.416 | 1.006 | 1.000 | 0.374 | 1.000 |
| 28-8 | 0.70 | 0.959 | 0.959 | 1.000 | 0.995 | 0.568 | 1.003 | 0.915 | 0.514 | 1.000 |
| 28-8 | 0.80 | 1.000 | 0.771 | 0.913 | 0.999 | 0.396 | 0.994 | 1.000 | 0.374 | 1.000 |
| 28-9 | 0.70 | 0.926 | 0.926 | 1.000 | 0.963 | 0.963 | 1.011 | 0.915 | 0.514 | 1.000 |
| 28-9 | 0.80 | 1.000 | 0.784 | 0.981 | 1.001 | 0.414 | 1.004 | 1.000 | 0.374 | 1.000 |
| 32-6 | 0.70 | 0.947 | 0.947 | 1.000 | 0.913 | 0.549 | 1.001 | 0.915 | 0.514 | 1.000 |
| 32-6 | 0.80 | 0.816 | 0.816 | 1.000 | 0.979 | 0.455 | 1.001 | 1.000 | 0.374 | 1.000 |
| 45-7 | 0.60 | 0.911 | 0.779 | 0.999 | 0.939 | 0.771 | 1.001 | 0.858 | 0.618 | 1.000 |
| 45-7 | 0.90 | 0.943 | 0.142 | 0.999 | 0.992 | 0.456 | 1.000 | 1.000 | 0.207 | 1.000 |
| 45-8 | 0.70 | 0.849 | 0.752 | 1.000 | 0.948 | 0.948 | 1.003 | 0.915 | 0.514 | 1.000 |
| 45-8 | 0.80 | 0.935 | 0.706 | 1.000 | 0.979 | 0.414 | 1.006 | 1.000 | 0.374 | 1.000 |
| 45-9 | 0.70 | 1.000 | 0.808 | 0.995 | 0.960 | 0.766 | 1.004 | 0.915 | 0.514 | 1.000 |
| 45-9 | 0.80 | 1.000 | 0.700 | 0.994 | 1.000 | 0.510 | 1.002 | 1.000 | 0.374 | 1.000 |

*Table A 1: Normalized left-bead, valley/intersection, and right-bead heights. Ground-truth and TOM baseline values are computed from numeric profile curves. CVAE values are estimated from the saved v7 prediction plots because the trained prediction arrays were not stored in the latest output folder. TOM is included only as a comparator.*

# Appendix B: AutoDL ML Model Predictions versus True Values

| True Valley Height | Predicted Valley Height by model trained on experimental data |
| --- | --- |
| 3.8300 | 3.6530 |
| 3.3000 | 3.5605 |
| 3.3300 | 3.1462 |
| 3.3400 | 2.9742 |
| 1.8600 | 3.1489 |
| 3.1900 | 3.3908 |
| 2.7900 | 3.3209 |
| 2.9800 | 2.8833 |
| 2.2200 | 2.3231 |
| 2.4200 | 2.5432 |
| 2.5900 | 2.5781 |
| 2.2800 | 2.0724 |
| 0.8400 | 1.0772 |
| 3.3600 | 3.8186 |
| 3.3100 | 3.2328 |
| 2.9000 | 3.0433 |
| 3.8700 | 3.2586 |
| 4.0500 | 4.6955 |
| 3.8900 | 3.5747 |
| 3.5600 | 3.1210 |
| 1.0200 | 1.9575 |
| 3.8100 | 3.4943 |
| 3.0000 | 3.0601 |
| 2.9800 | 2.9657 |
| 2.6300 | 2.7975 |
| 3.3800 | 2.3827 |
| 3.8200 | 3.8130 |
| 3.2700 | 3.3471 |
| 3.5400 | 3.4244 |
| 3.5300 | 3.2621 |
| 2.8000 | 2.9031 |
| 2.9700 | 2.8101 |
| 3.7100 | 3.5664 |
| 3.5900 | 3.5919 |
| 3.0700 | 3.0415 |
| 3.7500 | 3.7434 |
| 3.1700 | 3.8009 |
| 3.3700 | 3.2000 |
| 2.7300 | 2.7154 |
| 2.8400 | 2.8305 |
| 2.5900 | 2.3456 |
| 2.9500 | 2.8905 |
| 2.8100 | 2.8123 |
| 2.4800 | 2.7085 |

*Table B 1: Tabular ML model predictions of valley height from network trained on solely on experimental data*

| True Valley Height | Predicted Valley Height by model trained on experimental data + TOM predictions |
| --- | --- |
| 3.8300 | 3.3590 |
| 3.3000 | 3.5374 |
| 3.3300 | 3.1517 |
| 3.3400 | 2.9216 |
| 1.8600 | 2.7565 |
| 3.1900 | 3.6336 |
| 2.7900 | 3.5685 |
| 2.9800 | 2.8634 |
| 2.2200 | 2.7694 |
| 2.4200 | 2.3464 |
| 2.5900 | 2.6023 |
| 2.2800 | 1.9343 |
| 0.8400 | 1.0880 |
| 3.3600 | 3.6881 |
| 3.3100 | 2.9913 |
| 2.9000 | 3.2510 |
| 3.8700 | 3.6084 |
| 4.0500 | 4.3688 |
| 3.8900 | 3.1480 |
| 3.5600 | 3.0678 |
| 1.0200 | 1.6393 |
| 3.8100 | 3.1734 |
| 3.0000 | 3.1622 |
| 2.9800 | 2.9447 |
| 2.6300 | 2.7695 |
| 3.3800 | 2.3279 |
| 3.8200 | 3.9235 |
| 3.2700 | 3.3935 |
| 3.5400 | 3.2651 |
| 3.5300 | 3.4729 |
| 2.8000 | 2.7711 |
| 2.9700 | 2.8751 |
| 3.7100 | 3.6377 |
| 3.5900 | 3.8092 |
| 3.0700 | 3.2205 |
| 3.7500 | 3.6982 |
| 3.1700 | 3.7327 |
| 3.3700 | 3.2224 |
| 2.7300 | 2.6475 |
| 2.8400 | 2.4448 |
| 2.5900 | 2.4102 |
| 2.9500 | 2.8871 |
| 2.8100 | 2.6228 |
| 2.4800 | 2.7309 |

*Table B 2: Tabular ML model predictions of valley height from network trained on TOM predictions in addition to experimental data*